\documentclass[letterpaper]{article}
\usepackage[preprint]{aaai2027}
\usepackage[hyphens]{url}%
\usepackage{graphicx}%
\usepackage{natbib}%
\usepackage{caption}%
\usepackage{algorithm}
\usepackage{algpseudocode}

\usepackage{booktabs}

\usepackage{amsmath}
\usepackage{bm}
\usepackage{multirow}
\usepackage{pifont}
\usepackage{array}
\usepackage{colortbl}%
\definecolor{firstc}{RGB}{255,190,150}
\definecolor{secondc}{RGB}{255,235,150}

\title{VLA-ED: View-Level Asymmetric Environmental Change Detection via Adaptive Gaussian Splatting and Probabilistic Mask Learning}

\author{
    Teng Wang\textsuperscript{1}, Teng Yan\textsuperscript{1}, Zhenchao Qi\textsuperscript{1},
    Beibei Du\textsuperscript{2}, Bingzhuo Zhong\textsuperscript{1}\corresponding
}
\affiliations{
    \textsuperscript{1}The Hong Kong University of Science and Technology (Guangzhou), Guangzhou, China\\
    \textsuperscript{2}Shanghai Jiao Tong University, Shanghai, China\\
    {\small\texttt{bingzhuoz@hkust-gz.edu.cn}}
}

\begin{document}

\maketitle
\pagestyle{plain}
\thispagestyle{plain}

\begin{abstract}

Multi-view environmental change detection is challenging because viewpoint variation introduces severe projection ambiguity and makes direct 2D comparison unreliable. Existing methods either depend on viewpoint-sensitive image differencing or model all scene changes jointly, which often entangles deletion and addition cues in 3D. We present VLA-ED(\textbf{V}iew-\textbf{L}evel \textbf{A}symmetric \textbf{E}nvironmental \textbf{D}etection), a 3D Gaussian Splatting based framework that formulates change detection as an asymmetric decomposition problem. The method first reconstructs a reference scene from before-state views, then learns deletion masks on the anchored reference representation, and finally reconstructs residual additions from after-state observations. To enable multi-view consistent change localization, we attach learnable mask parameters to 3D Gaussians and optimize them with camera-specific objectives that separate reconstruction-preserving supervision from change-seeking supervision. We further use conservative dual-cue pruning to suppress unreliable changed primitives. Experiments on PASLCD show that VLA-ED improves average mIoU under the adopted scene-level evaluation protocol while maintaining competitive F1, with particularly clear benefits in scenes with larger viewpoint shifts. These results indicate that asymmetric 3D decomposition is a useful direction for pose-agnostic environmental change detection.

\end{abstract}

\section{Introduction}
\label{sec:intro}

Detecting environmental changes in 3D is a cornerstone of modern robotics, long-term mapping, and augmented reality. Unlike traditional 2D change detection on registered image pairs, reasoning about semantic 3D changes from multi-view images with varying camera poses presents a significant challenge. The same 3D modification appears differently across views, which demands robust 3D geometric reasoning to distinguish genuine scene alterations from simple viewpoint shifts.

Recent neural scene representations have made 3D reasoning more practical for this problem. In particular, 3D Gaussian Splatting (3DGS)~\cite{3dgs} provides efficient scene reconstruction and differentiable rendering, making it attractive for multi-view analysis. However, directly extending 3DGS to environmental change detection remains difficult. A single scene representation is not naturally suited to describing both pre-change and post-change states at once, and joint optimization can mix unchanged structure with change-related content. This issue is especially pronounced when scene changes have different physical meanings, such as object \textit{deletion} and object \textit{addition}. Treating these two cases as a single undifferentiated task often leads to entangled optimization and ambiguous change signals.

\begin{figure}[t]
  \centering
  \includegraphics[width=0.98\columnwidth]{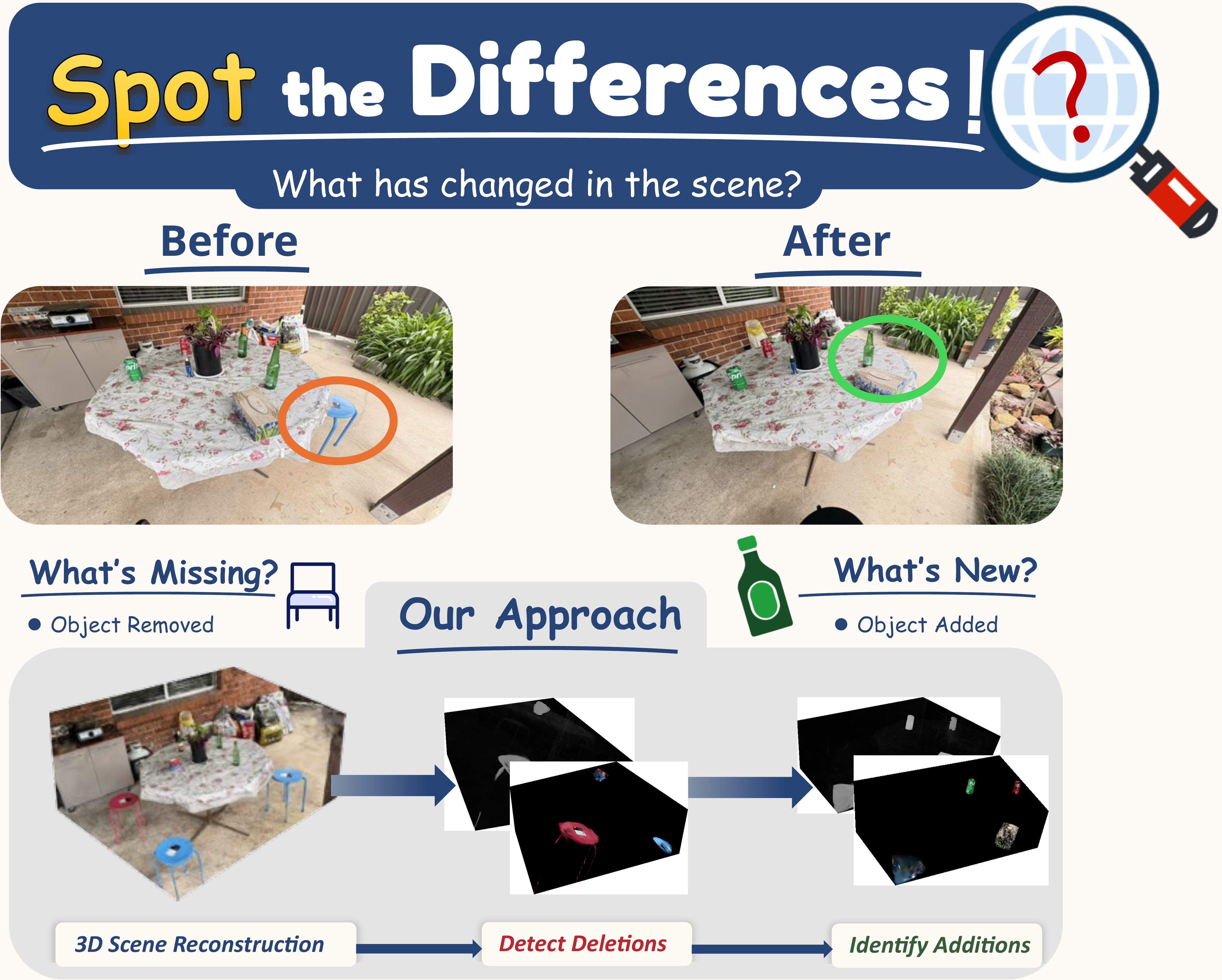}
  \caption{\textbf{Conceptual Illustration of Asymmetric Change Detection.} Under viewpoint changes, the same scene contains both deletion and addition. VLA-ED uses a deletion-first pipeline---reference reconstruction, deletion localization, and addition modeling---to decouple change types, while explicitly segmenting deleted and newly added objects with reduced cross-view projection ambiguity.}
  \label{fig:intro_concept}
\end{figure}

As illustrated in Figure~\ref{fig:intro_concept}, we argue that the problem is inherently \textbf{asymmetric}. The "before" scene, once reconstructed, provides a strong, reliable geometric and photometric prior. In contrast, "additions" represent novel, unconstrained information. We posit that by first solving the more constrained problem—identifying what is \textit{missing} from the reference model—we can dramatically simplify the subsequent, less constrained problem of modeling what is new.

This design enables decoupled environment segmentation. Content present in the before-scene but absent in the after-scene is identified as deletion, while newly introduced structures are segmented as additions.

Our technical innovations focus on converting mask learning from a high-dimensional semantic segmentation problem into a tractable one by anchoring on 3D structure. Rather than predicting masks in 2D image space, we perform \textit{Gaussian-level change segmentation} by attaching learnable parameters directly to 3D Gaussians and optimizing them through differentiable rendering. We introduce \textbf{Dual-Parameter semantic segmentation of Gaussians}. For each Gaussian primitive, we learn spatial probability ($\alpha_n^{\text{del}}$) and appearance signature ($f_n^{\text{del}}$) that jointly encode whether the primitive represents changed or unchanged content. Both parameters are initialized from the trained reference scene to inherit semantic grounding. This dual parameterization enables robust, multi-view consistent partitioning of the 3D scene into changed and unchanged Gaussian sets, while naturally respecting 3D occlusions and geometric consistency.

This paper introduces VLA-ED, built on an \textbf{Asymmetric Change Decomposition} strategy that treats change detection as a structured sequential process rather than a single task. Our contributions are threefold. First, a \textbf{View-Level Asymmetric Decomposition Framework}: a "deletion-first" paradigm that first leverages the reference scene to precisely identify deleted components, simplifying the subsequent task of modeling newly added objects from novel viewpoints. Second, \textbf{Dual-Parameter Gaussian Segmentation}: the spatial-appearance parameterization introduced above, optimized through multi-view consistent differentiable rendering and combined via conservative AND-logic thresholding (both $\alpha_n^{\text{del}} > 0.5$ \textit{and} $f_n^{\text{del}} > 0.5$) to prune only high-confidence changed Gaussians while preserving 3D geometric integrity. Third, \textbf{Disentangled Multi-Stage Optimization with Asymmetric Camera-Losses}: a training protocol that sequentially learns deletion masks, added geometry, and addition masks, with a camera-aware loss design that prevents gradient conflicts between before-state and after-state cameras.

In the challenging PASLCD dataset, VLA-ED achieves state-of-the-art average mIoU under the unified scene-level protocol, while preserving competitive F1 scores.

\section{Related Work}
\label{sec:related}

\subsection{3D Scene Reconstruction and Neural Representations}
Modern 3D scene reconstruction has shifted from explicit geometric models to neural implicit and explicit representations. NeRF~\cite{nerf} pioneered neural radiance fields, enabling high-quality novel view synthesis through coordinate-based MLPs, albeit with high computational cost. 3DGS~\cite{3dgs} dramatically improves efficiency by differentiable rendering of discrete 3D Gaussians, achieving real-time performance while maintaining photorealistic quality. Semantic Gaussians~\cite{semantic_gaussians} distill 2D semantic features into 3D Gaussians, and semantic NeRF~\cite{semantic_nerf} shows that enriching neural representations with semantic attributes improves interpretability.

\subsection{2D Change Detection}
Traditional change detection operates on spatially aligned, bi-temporal imagery. ChangeFormer~\cite{changeformer} uses transformer-based Siamese networks with spatial-temporal aggregation. DSIFN~\cite{dsifn} proposes the fusion of Siamese characters, while ScratchFormer~\cite{scratchformer} and CTD-Former~\cite{ctd_former} introduce modern architectural enhancements. VcT~\cite{vct} and SCD-SAM~\cite{scd_sam} further extend these paradigms. However, 2D methods fundamentally assume fixed viewpoints and break under camera pose variations, producing spurious parallax artifacts in unconstrained multi-view scenarios.

\subsection{3D-based Change Detection}
Recent works have taken change detection into the 3D space. C-NeRF~\cite{cnerf} pioneered NeRF-based change detection through directional consistency constraints. 3DGS-CD~\cite{3dgs_cd} extends 3DGS with zero-shot segmentation for object rearrangement. MV-3DCD~\cite{mvpacl} and Gaussian Difference~\cite{gaussian_diff} propose learning auxiliary change representations within 3D scene models.

\subsection{Asymmetric Learning and Temporal Scene Representations}
Asymmetric learning appears in video understanding (forward-backward consistency in optical flow) and few-shot learning (support-set anchoring). Temporal extensions of neural representations include D-NeRF~\cite{dnerf}, Nerfies~\cite{nerfies}, and continuous learning approaches such as GaussianUpdate~\cite{gaussian_update}, which model continuous dynamics or incremental updates.

\paragraph{Positioning our approach.}
VLA-ED differs from prior work along several dimensions. (1) \textbf{Asymmetric decomposition}: rather than jointly optimizing before/after models with symmetric losses, we exploit the asymmetry---the reference scene constrains deletions while additions remain unconstrained---optimizing each separately. (2) \textbf{Joint optimization during reconstruction}: unlike post-hoc comparison between independently trained models, VLA-ED optimizes change-aware attributes \textit{during} reference reconstruction on a single consistent geometry. (3) \textbf{Dual-parameter semantic segmentation}: complementary spatial and appearance parameters per Gaussian for multi-cue change reasoning, combined via conservative AND-logic. (4) \textbf{Discrete vs.\ continuous reasoning}: we target discrete semantic changes (object addition/deletion) across two temporal snapshots, suited to mapping and surveillance rather than continuous deformation.

\begin{figure*}[t]
  \centering
  \includegraphics[width=0.78\textwidth]{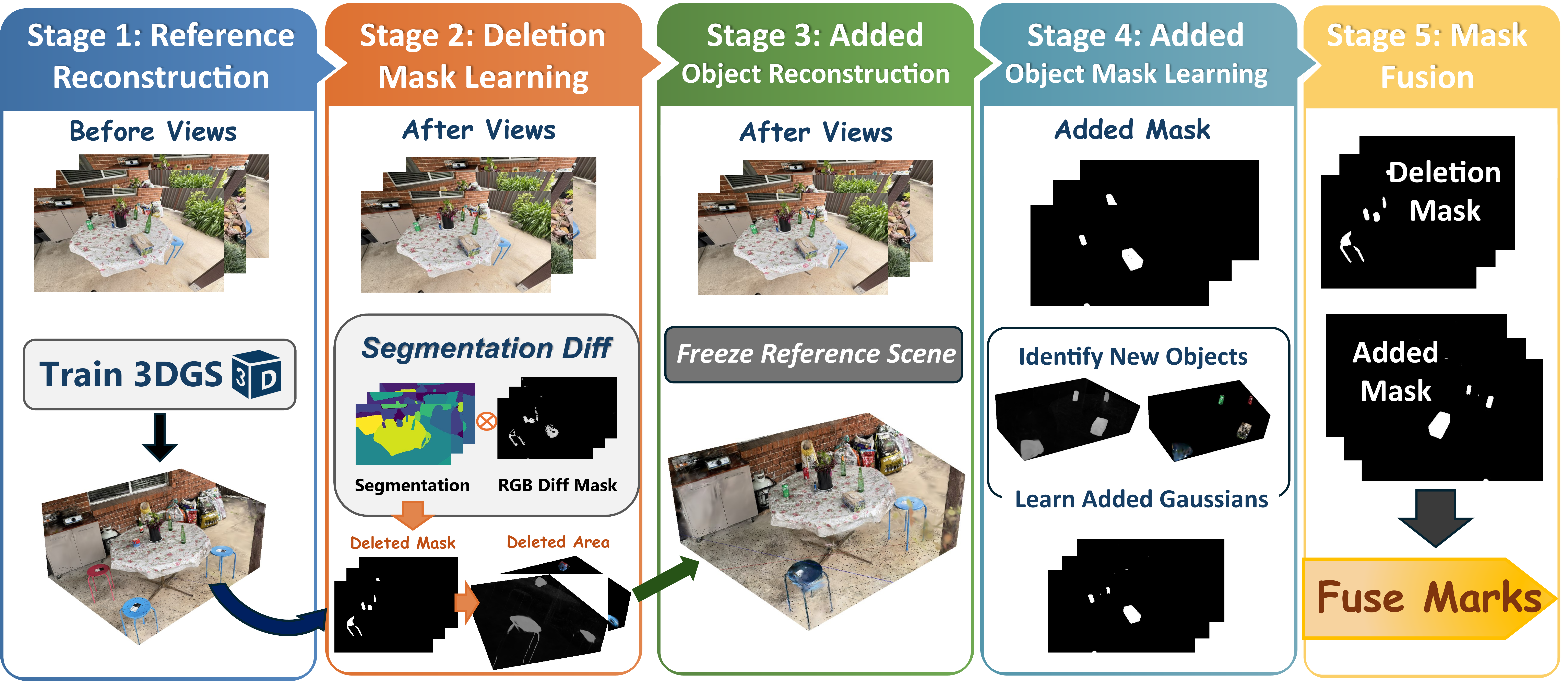}
  \caption{\textbf{VLA-ED Overview.} The pipeline has three stages, namely reference reconstruction from before-state views, asymmetric deletion/addition learning with camera-aware objectives, and final mask fusion for inference. This design enforces 3D geometric consistency for multi-view change localization.}
  \label{fig:pipeline}
\end{figure*}

\section{Method}
\label{sec:method}

\subsection{Problem Setup and Definitions}

We focus on multi-view environmental change detection where a 3D scene undergoes discrete semantic changes between two temporal states. Let $\mathcal{I}_{\text{before}} = \{I_i^{\text{before}} \mid i \in [1, N_c]\}$ denote the set of calibrated "before" images with known camera poses $\mathcal{C}_{\text{before}}$, and $\mathcal{I}_{\text{after}} = \{I_j^{\text{after}} \mid j \in [1, M_c]\}$ the corresponding "after" images with poses $\mathcal{C}_{\text{after}}$. Typically, $N_c \approx M_c \sim 40-50$ images per temporal state.

Environmental changes are decomposed into two complementary, asymmetric components, namely \textbf{Deletion} (objects or regions present in the before-state but absent in the after-state) and \textbf{Addition} (new objects or modified regions present in the after-state but not in the before-state).

For a point $p$ in the 3D space, we define its \textit{change label} $y_p \in \{0, 1\}^2$ as a binary vector, $y_p = (y_p^{\text{del}}, y_p^{\text{add}})$, where $y_p^{\text{del}} = 1$ if the point $p$ was deleted and $y_p^{\text{add}} = 1$ if the point $p$ was added. The task is to render multi-view consistent change masks on novel viewpoints by learning these change labels for each 3D Gaussian in the scene.

\subsection{Framework Overview}

VLA-ED addresses the detection of multi-view environmental changes through an asymmetric decomposition strategy, as illustrated in Figure \ref{fig:pipeline}. The framework is built on three core technical contributions. It includes (1) a \textbf{Dual-Parameter Gaussian Segmentation} scheme that partitions 3D Gaussians into changed/unchanged regions via learnable spatial and appearance parameters, (2) a \textbf{Hybrid Training Strategy} with camera-aware losses that prevents gradient conflicts between temporal states, and (3) a \textbf{Conservative AND-Logic Pruning} mechanism that combines dual parameters to identify only high-confidence changed Gaussians. The optimization procedure is summarized in Algorithm \ref{alg:main}.

\begin{algorithm}[t]
\caption{VLA-ED - Asymmetric Change Decomposition via Dual-Parameter Learning}\label{alg:main}
\begin{algorithmic}[1]
\State \textbf{Input} Before-images $\mathcal{I}_{\text{before}}$, After-images $\mathcal{I}_{\text{after}}$.
\State \textbf{Output} Final change mask renderable from any novel view.

\Procedure{VLA-ED}{$\mathcal{I}_{\text{before}}, \mathcal{I}_{\text{after}}$}
    \State \textit{Step 1 - Reference reconstruction}
    \State $\mathcal{G}_{\text{ref}} \gets \text{Train3DGS}(\mathcal{I}_{\text{before}})$ \Comment{Eq. \ref{eq:rgb_loss}}

    \State \textit{Step 2: Dual-parameter deletion learning}
    \State Freeze geometry of $\mathcal{G}_{\text{ref}}$
    \State Initialize $\alpha_n^{\text{del}} \gets \alpha_n^{\text{ref}}, f_n^{\text{del}} \gets c_n^{\text{ref}}$ \Comment{Eq. \ref{eq:param_init}}
    \State Generate pseudo-labels $\tilde{\boldsymbol{M}}_{\text{del}}$ via Eq. \ref{eq:pseudo_gt_deletion}
    \State Optimize dual parameters with camera-aware losses \Comment{Eq. \ref{eq:train_loss_del}, \ref{eq:test_loss_del}}
    \State Render deletion mask $M_{\text{del}}$ via Eq. \ref{eq:dual_param_mask_render}

    \State \textit{Step 3: Residual addition reconstruction}
    \State Initialize new Gaussians $\mathcal{G}_{\text{add}}$, freeze $\mathcal{G}_{\text{ref}}$
    \State Optimize $\mathcal{G}_{\text{add}}$ with photometric loss \Comment{Eq. \ref{eq:add_rgb_loss}}

    \State \textit{Step 4: Dual-parameter addition learning and pruning}
    \State Learn dual parameters $\alpha^{\text{add}}, f^{\text{add}}$ on $\mathcal{G}_{\text{add}}$ via Eq. \ref{eq:add_mask_loss}
    \State Render addition mask $M_{\text{add}}$ via Eq. \ref{eq:dual_param_mask_add}
    \State Prune Gaussians: $\text{keep}_n = \neg[(\alpha_n^{\text{del}} > 0.5) \land (f_n^{\text{del}} > 0.5)]$ \Comment{Eq. \ref{eq:pruning_criterion}}

    \State \textbf{return} Pruned $\mathcal{G}_{\text{ref}}$, masks $M_{\text{del}}, M_{\text{add}}$
\EndProcedure
\end{algorithmic}
\end{algorithm}

\subsection{Reference Scene Construction}

As a prerequisite for change detection, we establish a high-fidelity reference scene from before-state images using 3DGS. This reference model provides a strong geometric and photometric anchor for all subsequent change reasoning. We optimize the Gaussian set $\mathcal{G}_{\text{ref}}$ by minimizing the standard 3DGS photometric loss.
\begin{equation}
  \mathcal{L}_{\text{rgb}} = (1-\lambda_{\text{sim}})\, \ell_1(\hat{\boldsymbol{I}}, \boldsymbol{I}) + \lambda_{\text{sim}}(1-\text{SSIM}(\hat{\boldsymbol{I}}, \boldsymbol{I})),
  \label{eq:rgb_loss}
\end{equation}
where $\hat{\boldsymbol{I}}$ is the model rendering and $\boldsymbol{I} \in \mathcal{I}_{\text{before}}$. Following standard 3DGS training with adaptive densification, we obtain $\mathcal{G}_{\text{ref}}$ which encodes the clean geometry and appearance of the unchanged reference environment.

\subsection{Asymmetric Change Decomposition}

Rather than learning a single unified change model, we exploit the fundamental asymmetry of before/after states. The reference scene provides a strong constraint, while additions are unconstrained. We decompose change learning into deletion and addition branches, each with specialized treatment.

\subsubsection{Deletion Learning via Dual-Parameter Parameterization}

To identify deleted content, we freeze the reference geometry and learn two complementary parameters per Gaussian, enabling robust spatial-based and appearance-based change signals.

\paragraph{Parametric Representation.}
To partition the reference Gaussians into changed and unchanged regions, we employ a dual-parameter semantic segmentation design. For each Gaussian $g_n \in \mathcal{G}_{\text{ref}}$, we learn complementary parameters that jointly encode whether the primitive belongs to the changed or unchanged subset through a \textbf{spatial probability} $\alpha_n^{\text{del}} \in [0,1]$ capturing whether the Gaussian's geometry underwent change (providing spatial segmentation signal), and an \textbf{appearance signature} $f_n^{\text{del}} \in [0,1]$ encoding distinctive photometric changes (providing appearance segmentation signal). These two parameters together form a learnable segmentation mask over the Gaussian set, enabling semantic partitioning of changed and unchanged 3D primitives.

A critical design choice is the initialization strategy. Both parameters are seeded from the reference model.
\begin{equation}
  \alpha_n^{\text{del}}(t=0) \gets \alpha_n^{\text{ref}}, \quad f_n^{\text{del}}(t=0) \gets c_n^{\text{ref}},
  \label{eq:param_init}
\end{equation}
where $\alpha_n^{\text{ref}}$ and $c_n^{\text{ref}}$ come from the trained reference model. This initialization ensures that the parameters inherit semantic meaning, avoiding pathological solutions where untrained priors lead to uninformative all-black masks.

\paragraph{Differentiable Mask Synthesis.}
The deletion mask for a pixel is computed by accumulating the parametric contributions during rendering.
\begin{equation}
  M_{\text{del}}(x,y) = \sum_{n=1}^{N} \alpha_n^{\text{del}} \cdot \text{sigmoid}(f_n^{\text{del}}) \cdot \alpha_n'(x,y),
  \label{eq:dual_param_mask_render}
\end{equation}
where $\alpha_n'(x,y) = \alpha_n^{\text{ref}}(x,y) \prod_{k=1}^{n-1}(1-\alpha_k^{\text{ref}}(x,y))$ is the contribution weighted by reference opacity. Crucially, this rendering pipeline respects 3D occlusions. Gaussians occluded in certain views automatically contribute zero, naturally enforcing geometric consistency across viewpoints.

\paragraph{Self-Supervised Change Signals.}
Since manual change annotations are prohibitive, we construct training signals by comparing reference predictions against after-state observations. Mismatches identify likely deletions.
\begin{equation}
  \mathbf{D}_{\text{diff}}(x,y) = \|\hat{\mathbf{I}}_{\text{ref}}(\mathcal{C}_{\text{after}}) - \mathbf{I}_{\text{after}}(x,y)\|_2.
  \label{eq:diff_map_deletion}
\end{equation}
The difference map is thresholded and cleaned through morphological opening.
\begin{equation}
  \tilde{\mathbf{M}}_{\text{del}} = \text{MorphOpen}(\mathbf{D}_{\text{diff}} > T, k=5),
  \label{eq:pseudo_gt_deletion}
\end{equation}
where $T=0.5$. This captures rendering mismatches, which indicate regions where the reference geometry fails to explain observations—a direct signature of deletion.

\paragraph{Camera-Aware Hybrid Training.}
A key insight is that before-state and after-state cameras serve different roles. Naive joint optimization creates conflicting gradient signals. One objective preserves RGB fidelity, while the other learns from photometric differences. We address this through \textbf{role-specific loss objectives}. First, \textbf{before-state cameras optimize} RGB reconstruction fidelity plus mask consistency (enforcing $M_{\text{del}} \approx 0$).
\begin{equation}
  \mathcal{L}_{\text{before}} = \mathcal{L}_{\text{rgb}} + w_{\text{mask}} \mathcal{L}_{\text{mask}}(M_{\text{del}}, \mathbf{0}).
  \label{eq:train_loss_del}
\end{equation}
Conversely, \textbf{after-state cameras optimize} solely mask prediction against pseudo-labels, with RGB mismatches expected.
\begin{equation}
  \mathcal{L}_{\text{after}} = \mathcal{L}_{\text{mask}}(M_{\text{del}}, \tilde{\mathbf{M}}_{\text{del}}).
  \label{eq:test_loss_del}
\end{equation}

This camera-aware strategy prevents gradient conflict. Before-state cameras preserve reconstruction quality, while after-state cameras drive robust change learning.

\subsubsection{Addition Learning via Residual Reconstruction}

After identifying deletions, we model additions through a complementary branch. Unlike deletions (constrained by the reference), additions are unconstrained—they must be learned entirely from post-change observations.

We employ a residual reconstruction strategy, which introduce fresh Gaussians $\mathcal{G}_{\text{add}}$ initialized randomly, while keeping $\mathcal{G}_{\text{ref}}$ frozen. This ensures $\mathcal{G}_{\text{add}}$ explains only residual content unexplained by the reference.
\begin{equation}
\begin{split}
  \mathcal{L}_{\text{add}}^{\text{rgb}} = {}& (1-\lambda_{\text{sim}})\, \ell_1(\hat{\mathbf{I}}_{\text{ref+add}}, \mathbf{I}_{\text{after}}) \\
  & + \lambda_{\text{sim}}(1-\text{SSIM}(\hat{\mathbf{I}}_{\text{ref+add}}, \mathbf{I}_{\text{after}})),
  \label{eq:add_rgb_loss}
\end{split}
\end{equation}
where $\hat{\mathbf{I}}_{\text{ref+add}}$ is the combined rendering. The frozen reference acts as a strong inductive bias, guiding $\mathcal{G}_{\text{add}}$ to reconstruct only missing modifications. This decomposition reduces the solution space, improving convergence versus joint training.

\subsection{Consistent Mask Prediction and Gaussian Segmentation}

Following geometry learning, we identify which primitives represent genuine changes through dual-parameter masking, applied independently to additions.
Addition parameters are learned on $\mathcal{G}_{\text{add}}$ with fresh initialization (independent of reference). The addition mask is rendered as follows.
\begin{equation}
  M_{\text{add}}(x,y) = \sum_{m=1}^{M} \alpha_m^{\text{add}} \cdot \text{sigmoid}(f_m^{\text{add}}) \cdot \beta_m'(x,y),
  \label{eq:dual_param_mask_add}
\end{equation}
where $\beta_m'(x,y)$ is the combined contribution during rendering. Addition supervision is constructed symmetrically.
\begin{equation}
  \tilde{\mathbf{M}}_{\text{add}} = \text{MorphOpen}(\|\hat{\mathbf{I}}_{\text{ref}} - \mathbf{I}_{\text{after}}\|_2 > T, k=5),
  \label{eq:pseudo_gt_addition}
\end{equation}

Since only after-state observations constrain additions, we use the following objective.
\begin{equation}
  \mathcal{L}_{\text{add}}^{\text{mask}} = \mathcal{L}_{\text{mask}}(M_{\text{add}}, \tilde{\mathbf{M}}_{\text{add}}),
  \label{eq:add_mask_loss}
\end{equation}
\paragraph{Conservative Gaussian Segmentation.}
Following mask learning, we finalize the Gaussian segmentation by identifying which primitives reliably correspond to changed regions. Rather than single-parameter thresholding (which produces unreliable segmentation), we employ conservative AND-logic over both learned parameters.
\begin{equation}
  \text{changed}_n = (\alpha_n^{\text{del}} > \tau_\alpha) \land (f_n^{\text{del}} > \tau_f),
  \label{eq:pruning_criterion}
\end{equation}
where thresholds are set to $\tau_\alpha = \tau_f = 0.5$. This AND-logic ensures that only Gaussians exhibiting strong agreement between spatial and appearance signals are marked as changed, effectively performing high-confidence semantic segmentation. Geometrically, it partitions the 3D space into changed regions (marked Gaussians) and unchanged background (remaining Gaussians), dramatically reducing spurious false positives from noisy single-parameter decisions.

\subsection{Inference - Unified Change Prediction}

At inference on novel views, we render both deletion and addition signals and integrate them into change predictions using a pixelwise maximum, described by
\begin{equation}
  M_{\text{final}}(x,y) = \max(M_{\text{del}}(x,y), M_{\text{add}}(x,y)).
  \label{eq:fusion}
\end{equation}
This fusion combines the two change responses without an additional parameterized fusion network.

\section{Experiments}
\label{sec:experiments}

\subsection{Dataset and Experimental Setup}

\paragraph{PASLCD Dataset.}
We used the PASLCD (Pose-Agnostic Scene Level Change Detection) dataset containing 10 diverse indoor and outdoor environments, including Cantina, Lounge, Printing Area, Lunch Room, Meeting Room, Garden, Pots, Zen, Playground, and Porch. Each environment includes $\sim$45 calibrated multi-view images from the before state and after state, with 2 change instances per environment (20 total test cases). The ground-truth binary masks distinguish deleted and added regions. The image resolution is $1024 \times 768$.

\paragraph{Baselines.}
We compare VLA-ED against diverse representative baselines, including \textbf{SplatPose}~\cite{kruse2024splatpose}, \textbf{CSCDNet}~\cite{sakurada_weakly_2020}, and \textbf{CYWS-2D}~\cite{cyws3d}. Their reported numbers are taken from the MV-3DCD benchmark paper under the same PASLCD evaluation protocol. We further benchmark against state-of-the-art multi-view methods, namely \textbf{3DGS-CD}~\cite{3dgs_cd} and \textbf{MV-3DCD}~\cite{mvpacl} (using published PASLCD benchmark numbers). To ensure a fair comparison for 3DGS-CD on the challenging small-change environments characteristic of PASLCD, we evaluate it utilizing detection-based masks from 3DGS-CD and further report \textbf{Ours (Det. Mask)}, which denotes the training-mask output from our 3DGS-CD-based detection stage before final rendering, and \textbf{Ours} as the final VLA-ED result under this unified protocol. For ablation, we also include a \textbf{Diff-Feature} input (from MV-3DCD~\cite{mvpacl}) as an alternative mask source.

\paragraph{Metrics.}
mIoU (mean Intersection-over-Union) and F1-score on full-resolution binary change masks, reported per scene and averaged across all scenes.

\paragraph{Implementation and Reproducibility Details.}
Our training schedule allocates 7k/3k/5k/5k iterations to Stages 1--4 (20k total). Following Eq.~\ref{eq:param_init}, the change opacity $\alpha_n^{\text{del}}$ and feature $f_n^{\text{del}}$ are strictly initialized from the trained reference scene, preventing pathological all-black masks. Deletion pseudo-labels (Eq.~\ref{eq:diff_map_deletion}--\ref{eq:pseudo_gt_deletion}) and addition pseudo-labels (Eq.~\ref{eq:pseudo_gt_addition}) both use photometric differencing thresholded at $0.5$ with morphological opening. Gaussian pruning (Eq.~\ref{eq:pruning_criterion}) requires both parameters to exceed $0.5$, and inference (Eq.~\ref{eq:fusion}) fuses branches via a non-parametric maximum, requiring no learned post-processing.

The reported \textbf{VLA-ED (re-eval)} numbers in Table~\ref{tab:main_results} are obtained by averaging two instances per scene and then averaging over all 10 scenes.

\subsection{Main Results}

\begin{table*}[t]
\centering
\caption{Quantitative results on the PASLCD dataset~\cite{mvpacl}. For each scene, \colorbox{firstc}{orange} marks the best-performing method and \colorbox{secondc}{yellow} the second-best, ranked separately for mIoU and F1.}
\footnotesize
\setlength{\tabcolsep}{1.9pt}
\begin{tabular}{lccccccccccccccc}
\toprule
\multirow{2}{*}{Scene} & \multirow{2}{*}{FF/360} & \multicolumn{2}{c}{SplatPose} & \multicolumn{2}{c}{CSCDNet} & \multicolumn{2}{c}{CYWS-2D} & \multicolumn{2}{c}{3DGS-CD} & \multicolumn{2}{c}{MV-3DCD} & \multicolumn{2}{c}{Ours (Det. Mask)} & \multicolumn{2}{c}{Ours} \\
\cmidrule(lr){3-4} \cmidrule(lr){5-6} \cmidrule(lr){7-8} \cmidrule(lr){9-10} \cmidrule(lr){11-12} \cmidrule(lr){13-14} \cmidrule(lr){15-16}
& & mIoU $\uparrow$ & F1 $\uparrow$ & mIoU $\uparrow$ & F1 $\uparrow$ & mIoU $\uparrow$ & F1 $\uparrow$ & mIoU $\uparrow$ & F1 $\uparrow$ & mIoU $\uparrow$ & F1 $\uparrow$ & mIoU $\uparrow$ & F1 $\uparrow$ & mIoU $\uparrow$ & F1 $\uparrow$ \\
\midrule
Cantina & FF & 0.188 & 0.304 & 0.079 & 0.138 & 0.277 & 0.408 & 0.444 & 0.595 & \cellcolor{secondc}0.580 & \cellcolor{secondc}0.729 & 0.541 & 0.685 & \cellcolor{firstc}\textbf{0.652} & \cellcolor{firstc}\textbf{0.783} \\
Lounge & FF & 0.262 & 0.410 & 0.195 & 0.318 & 0.221 & 0.348 & 0.432 & 0.574 & 0.463 & 0.626 & \cellcolor{secondc}0.543 & \cellcolor{secondc}0.689 & \cellcolor{firstc}\textbf{0.587} & \cellcolor{firstc}\textbf{0.726} \\
Printing Area & FF & 0.183 & 0.288 & 0.147 & 0.246 & 0.327 & 0.457 & 0.423 & 0.568 & 0.588 & \cellcolor{secondc}0.734 & \cellcolor{secondc}0.593 & 0.727 & \cellcolor{firstc}\textbf{0.697} & \cellcolor{firstc}\textbf{0.812} \\
Lunch Room & 360 & 0.133 & 0.215 & 0.035 & 0.062 & 0.123 & 0.204 & 0.295 & 0.385 & \cellcolor{secondc}0.389 & \cellcolor{secondc}0.546 & 0.367 & 0.487 & \cellcolor{firstc}\textbf{0.466} & \cellcolor{firstc}\textbf{0.588}  \\
Meeting Room & 360 & 0.130 & 0.211 & 0.213 & 0.330 & 0.138 & 0.233 & 0.218 & 0.322 & \cellcolor{firstc}\textbf{0.350} & \cellcolor{firstc}\textbf{0.507} & 0.211 & 0.306 & \cellcolor{secondc}0.247 & \cellcolor{secondc}0.367 \\
Garden & FF & 0.185 & 0.300 & 0.241 & 0.383 & \cellcolor{secondc}0.346 & \cellcolor{secondc}0.509 & 0.218 & 0.344 & \cellcolor{firstc}\textbf{0.436} & \cellcolor{firstc}\textbf{0.601} & 0.223 & 0.346 & 0.342 & 0.498 \\
Pots & FF & 0.140 & 0.290 & 0.022 & 0.041 & 0.351 & 0.531 & 0.487 & 0.628 & 0.540 & 0.693 & \cellcolor{secondc}0.692 & \cellcolor{secondc}0.801 & \cellcolor{firstc}\textbf{0.734} & \cellcolor{firstc}\textbf{0.835} \\
Zen & FF & 0.186 & 0.296 & 0.010 & 0.018 & 0.450 & 0.575 & \cellcolor{secondc}0.502 & 0.617 & 0.500 & \cellcolor{secondc}0.633 & 0.489 & 0.611 & \cellcolor{firstc}\textbf{0.582} & \cellcolor{firstc}\textbf{0.688} \\
Playground & 360 & 0.081 & 0.133 & 0.134 & 0.219 & 0.059 & 0.107 & 0.151 & 0.218 & 0.249 & 0.378 & \cellcolor{firstc}\textbf{0.391} & \cellcolor{firstc}\textbf{0.522} & \cellcolor{secondc}0.306 & \cellcolor{secondc}0.427 \\
Porch & 360 & 0.239 & 0.363 & 0.176 & 0.292 & 0.439 & 0.607 & 0.576 & 0.699 & 0.518 & 0.676 & \cellcolor{firstc}\textbf{0.618} & \cellcolor{secondc}0.737 & \cellcolor{secondc}0.596 & \cellcolor{firstc}\textbf{0.738} \\
\midrule
Average & -- & 0.173 & 0.281 & 0.125 & 0.204 & 0.273 & 0.398 & 0.374 & 0.495 & 0.461 & \cellcolor{secondc}0.612 & \cellcolor{secondc}0.467 & 0.591 & \cellcolor{firstc}\textbf{0.521} & \cellcolor{firstc}\textbf{0.646}  \\
\bottomrule
\end{tabular}
\label{tab:main_results}
\end{table*}

\begin{figure*}[t]
  \centering
  \includegraphics[width=0.97\textwidth]{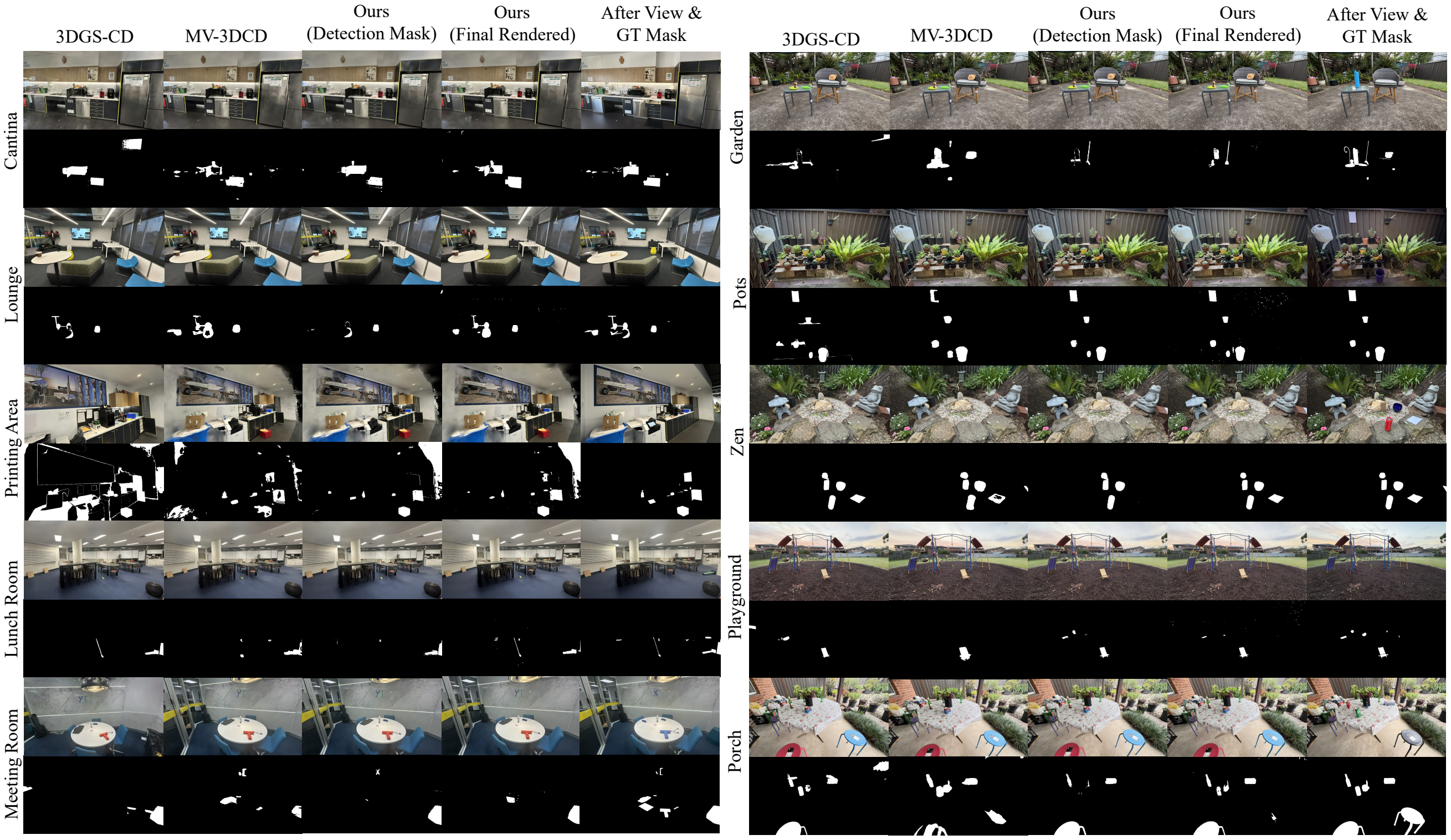}
  \caption{\textbf{Qualitative Comparison against Multi-view Baselines.} Columns from left to right are 3DGS-CD, MV-3DCD, Ours (Det. Mask), Ours (Final Rendered), and after-state view with GT mask. Across representative PASLCD scenes, our final output shows cleaner boundaries and fewer scattered false positives.}
  \label{fig:qualitative}
\end{figure*}

\begin{figure*}[t]
  \centering
  \includegraphics[width=0.91\textwidth]{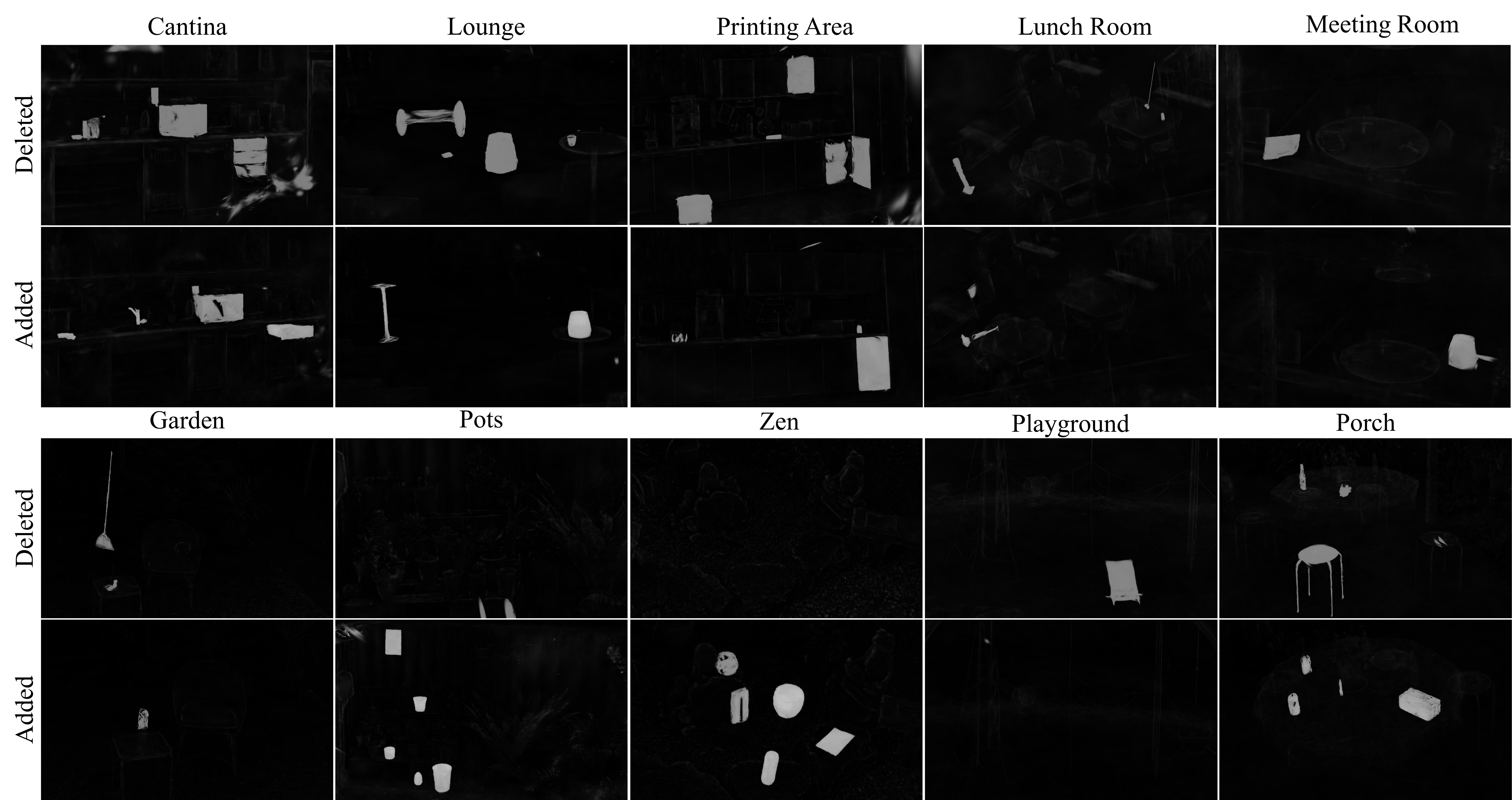}
  \caption{\textbf{3D Change Representation in Gaussian Space.} Visualization of the 3D segmentation results, where the scene is partitioned into deleted and added regions by rendering learned change parameters. The asymmetric decomposition separates complementary change types in 3D space, improving interpretability under viewpoint variation.}
  \label{fig:3d_vis}
\end{figure*}
Table~\ref{tab:main_results} demonstrates scene-wise comparisons across the PASLCD benchmark. We evaluate representative baselines including SplatPose~\cite{kruse2024splatpose}, CSCDNet~\cite{sakurada_weakly_2020}, CYWS-2D~\cite{cyws3d}, and multi-view 3D methods (3DGS-CD~\cite{3dgs_cd}, MV-3DCD~\cite{mvpacl}), followed by our intermediate training-mask output (Ours (Det. Mask)) and final output (Ours). For fair evaluation on PASLCD's small-change cases, we adapt 3DGS-CD using detection-based masks. The reported SplatPose, CSCDNet, and CYWS-2D results are taken from the MV-3DCD paper under the same benchmark protocol. As highlighted in the table, VLA-ED (Ours) ranks first or second on both metrics in 9 of the 10 scenes and achieves the best average mIoU (0.521) and F1 (0.646) overall, with MV-3DCD taking the top spot on Meeting Room and Garden and Ours (Det. Mask) leading on Playground, indicating robust but not universal localization gains under viewpoint variation.

\subsection{Ablation Study}

\begin{table}[t]
\centering
\caption{\textbf{Ablation Analysis Demonstrating Component Importance.}}
\footnotesize
\renewcommand{\arraystretch}{0.9}
\begin{tabular}{p{5.4cm}cc}
\toprule
\textbf{Configuration} & mIoU & F1 \\
\midrule
Diff-Feature input (MV-3DCD) & 0.264 & 0.382 \\
Ours (Det. Mask) baseline & 0.467 & 0.591 \\
Diff-Feature input + our downstream training & 0.392 & 0.532 \\
Ours (Det. Mask) + our downstream training & \textbf{0.521} & \textbf{0.646} \\
\bottomrule
\end{tabular}
\label{tab:ablation}
\end{table}

Table~\ref{tab:ablation} highlights two key findings. First, our detection-stage mask source is markedly stronger than direct Diff-Feature input (0.467 vs. 0.264 mIoU), indicating that high-quality initialization is critical for robust change localization. Second, downstream training consistently improves both inputs. It raises Diff-Feature performance from 0.264 to 0.392 mIoU and further boosts Ours (Det. Mask) from 0.467 to 0.521 mIoU and from 0.591 to 0.646 in F1. Together, these results show that strong initialization and geometry-aware downstream optimization are complementary.

\begin{figure}[t]
  \centering
  \includegraphics[width=0.78\columnwidth]{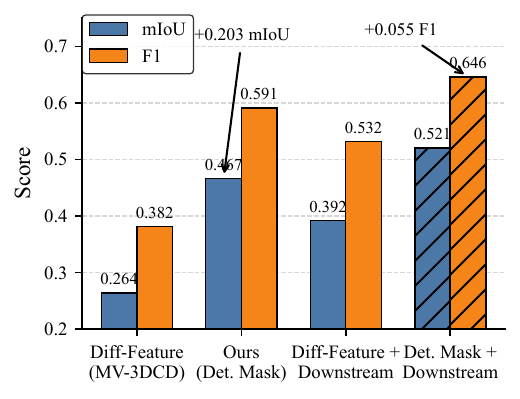}
  \caption{\textbf{Ablation of Mask Source and Downstream Training.} Grouped bars compare the four configurations in Table~\ref{tab:ablation} using mIoU and F1. Ours (Det. Mask) provides a stronger initialization, and downstream training further improves the final result.}
  \label{fig:ablation_vis}
\end{figure}

\subsection{Per-Scene Breakdown}

Detailed trends per-scene are summarized in Table~\ref{tab:main_results}. Our method demonstrates maximal effectiveness on complex outdoor layouts and under long-baseline viewpoint shifts (e.g., Pots, Porch, Zen, and Playground), where 3D geometric anchoring effectively filters out 2D pixel misalignments. Conversely, performance drops in certain indoor and semi-indoor scenes (e.g., Garden, Lunch Room, Meeting Room) with small reflective regions and limited effective object resolution, where local glass reflections and fine-scale boundaries degrade early 2D segmentation quality and propagate errors to downstream optimization.

\subsection{Qualitative Results}

Visually (Figure~\ref{fig:qualitative}), VLA-ED produces sharper, cleaner masks than strong 2D and 3D baselines. The 2D-based CSCDNet generates scattered false positives under multi-view baseline variance, and the 3D proxy SplatPose struggles to separate coupled environmental factors. In contrast, VLA-ED's asymmetric 3D grounding (visualized directly in 3D property space in Figure~\ref{fig:3d_vis}) enforces high spatial coherence, naturally resolving ambiguities caused by severe viewpoint shifts.

\subsection{Efficiency Analysis}

\begin{table}[t]
\centering
\caption{\textbf{Computational Cost Comparison (per scene).}}
\footnotesize
\renewcommand{\arraystretch}{0.9}
\begin{tabular}{p{3.7cm}>{\centering\arraybackslash}p{1.1cm}>{\centering\arraybackslash}p{1.7cm}}
\toprule
\textbf{Method} & Training (h) & GPU Mem (peak) (GB) \\
\midrule
3DGS-CD baseline & 0.49 & 9.4 \\
MV-3DCD & 0.59 & 3.92 \\
Ours (Det. Mask) baseline & 0.47 & 36.7 \\
Ours downstream training & 1.18 & 4.8 \\
\bottomrule
\end{tabular}
\label{tab:efficiency}
\end{table}

Table~\ref{tab:efficiency} reports per-scene training cost. MV-3DCD~\cite{mvpacl} requires 0.59~h and 3.92~GB versus 1.18~h and 4.80~GB for our downstream stage, under the same evaluation protocol.

\section{Discussion}
\label{sec:discussion}

VLA-ED's gains stem from three design choices. First, single-parameter predictions are ambiguous---a low value may mean geometric conservation, poor appearance match, or a weak training signal---so we require consensus between spatial ($\alpha_n^{\text{del}}$) and appearance ($f_n^{\text{del}}$) cues via AND-logic thresholding (Eq.~\ref{eq:pruning_criterion}). Second, optimizing before- and after-state cameras with a single loss creates gradient conflicts between preserving before-state fidelity and fitting mismatched after-state content; we instead assign \textit{different} objectives per camera set---RGB+mask before, mask-only after---which preserves supervision quality. Third, grounding masks in a 3DGS representation (Eq.~\ref{eq:dual_param_mask_render}) enforces geometric consistency across views, suppressing the viewpoint- and reflection-induced false positives common to 2D methods (Figure~\ref{fig:qualitative}).

\textbf{Limitations.} VLA-ED targets discrete, rigid changes rather than continuous deformation, remains sensitive to strong illumination shifts and non-stationary reflections, and incurs non-trivial offline training cost---directions we leave to future work.

\section{Conclusion}

This paper introduces VLA-ED, a view-level framework that reformulates multi-view environmental change detection as an asymmetric decomposition problem with dual-parameter mask learning. Our contributions---dual-parameter change representation, reference-scene initialization, camera-asymmetric losses, and conservative Gaussian pruning---decouple deletions from additions and enforce multi-view occlusion consistency through differentiable rendering. VLA-ED achieves higher mIoU while preserving strong F1, pointing toward interpretable, geometrically grounded scene reasoning for robotic mapping.

\bibliography{main}

\end{document}